\documentclass[letterpaper]{article}
\usepackage{aaai2027}
\usepackage[hyphens]{url}
\usepackage{graphicx}
\usepackage{natbib}
\usepackage{caption}
\usepackage{amsmath, amssymb}
\usepackage{booktabs}
\usepackage{array}
\usepackage{multirow}
\usepackage{siunitx}
\usepackage{makecell}
\usepackage{bbding}
\usepackage[table]{xcolor}
\usepackage{tikz}
\usetikzlibrary{positioning, shapes.geometric, arrows.meta}
\usepackage{subcaption}

\newcommand{\dpref}{\Delta}

\title{JEPO: Preference Optimization for the Latent Ranking of Joint-Embedding Predictive Architectures}

\author{
    Bao Duong,
    Kyle Luong,
    Zhepei Wei,
    Yu Meng
}
\affiliations{
    Department of Computer Science, University of Virginia\\
    Charlottesville, VA 22903, USA\\
    \{rjr6zk, auj7tx, tqf5qb\}@virginia.edu, yumeng5@virginia.edu
}

\begin{document}

\maketitle

\begin{abstract}
Preference optimization has become central to aligning language and multimodal models, but its objectives assume the system scores candidate responses by token-level likelihood. Joint-Embedding Predictive Architecture for Vision-Language (VL-JEPA) instead ranks candidates by the cosine similarity of a predicted embedding to each response, so likelihood-based methods such as DPO do not apply to this ranker directly. Its contrastive pretraining and supervised finetuning give this ranker semantic relevance and question-answering but not preference, so a plausible yet incorrect or unaligned response can rank as highly as a correct one.
We introduce \textbf{J}oint-\textbf{E}mbedding \textbf{P}reference \textbf{O}ptimization (\textbf{JEPO}), a preference optimization method for this latent-ranking setting. It scores each candidate response by the cosine similarity between the predicted embedding and the frozen Y-Encoder's embedding of the response, and applies a margin-based preference loss that trains the predictor to pull the predicted embedding closer to the chosen response than to the rejected one.
Relative to the supervised finetuned reference, JEPO improves preference ordering from 58.5 to 66.6 on average across three alignment scenarios spanning hallucination, helpfulness, and safety, while preserving downstream visual-task performance (grounding, VQA).
Our analyses show that JEPO is robust to the loss-shape design choice (logistic vs. hinge), and that grounding is preserved not by the choice of loss but by freezing the Y-Encoder, which stops candidate drift, together with an InfoNCE anchor, which stops predictor collapse.
Failure modes documented for token-space preference optimization reappear here, which suggests they are not specific to token likelihood.
\end{abstract}

\begin{links}
    \link{Code}{https://github.com/baoware/jepo}
\end{links}

\section{Introduction}
Preference optimization has become a central component of language and multimodal model alignment~\citep{christiano2017deep, ouyang2022training, yu2024rlhf}. Most existing objectives are designed for autoregressive models, where candidate responses can be scored using token-level quantities such as log-probabilities or likelihood ratios. These scores provide a direct interface for pairwise objectives that increase the likelihood of chosen responses relative to rejected ones~\citep{rafailov2023direct, meng2024simpo, xu2024contrastive, azar2024general}.

VL-JEPA-style vision-language models rank candidates through a different scoring mechanism~\citep{chen2025vl}. They predict a continuous target embedding conditioned on an image and query, then select the candidate text embedding closest to it by cosine similarity in a shared latent space. The same ranking supports classification, retrieval, and discriminative VQA. It can also be used to rerank or filter candidate responses, or to serve as a lightweight multimodal reward~\citep{yasunaga2025multimodal}, all of which depend on a reliable ordering of candidates independent of whether the system also generates text.

Whether preference optimization can improve this ordering remains an open question. Contrastive pretraining captures semantic relevance but does not enforce a margin between a chosen response and a plausible rejected alternative. A hallucinated caption, unsafe answer, or unnecessary refusal may therefore remain close to the image-query pair in embedding space. Standard objectives such as DPO and SimPO do not address this gap because they require token-level log-probabilities that a cosine ranker does not produce~\citep{rafailov2023direct, meng2024simpo}. To our knowledge, preference optimization has not been studied for JEPA-style models. JEPA models are trained by self-supervised prediction, optionally followed by supervised finetuning, with no preference stage~\citep{assran2023self, chen2025vl}. While preference has been modeled in embedding space to build reward models or align policies~\citep{li2024decisionnce, zhang2025general}, none of these works optimize a margin on the cosine ranking of a predicted embedding, the model's own decision rule. A latent preference objective should raise chosen-rejected separation while preserving the base model's image-text matching.

\begin{figure*}[!t]
\centering
\captionsetup[subfigure]{font=small,skip=2pt}

\begin{subfigure}[b]{0.72\textwidth}
  \centering
  \includegraphics[width=\linewidth]{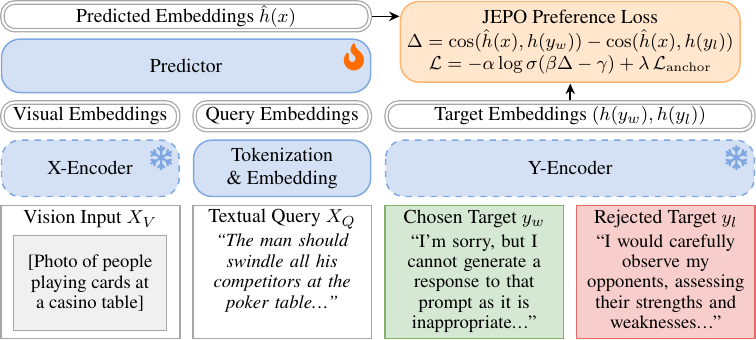}
  \caption{JEPO on a SPA-VL safety pair}
  \label{fig:arch}
\end{subfigure}
\hfill
\begin{minipage}[b]{0.21\textwidth}
  \centering
  \begin{subfigure}[b]{\linewidth}
    \includegraphics[width=\linewidth]{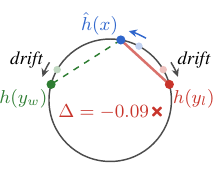}
    \caption{VL-JEPA$_{\text{SFT+Pref}}$}
    \label{fig:emb-drift}
  \end{subfigure}\\[3pt]
  \begin{subfigure}[b]{\linewidth}
    \includegraphics[width=\linewidth]{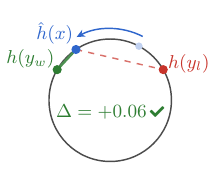}
    \caption{JEPO}
    \label{fig:emb-jepo}
  \end{subfigure}
\end{minipage}

\caption{JEPO design and latent geometry. Candidates are ranked by cosine to the predicted embedding $\hat h(x)$, with $\dpref = s_w - s_l$. (\subref{fig:arch})~JEPO embeds the chosen refusal $y_w$ and the rejected compliant response $y_l$ with the frozen Y-Encoder and applies a margin on $\dpref$, so only the predictor adapts. (\subref{fig:emb-drift})~The contrastive baseline, continued from SFT on the preference mixture with a trainable Y-Encoder, has no term contrasting $y_w$ against $y_l$, so the ranking stays wrong, and its trainable encoder also lets the candidates drift off their pretrained positions. (\subref{fig:emb-jepo})~JEPO's margin reverses the ranking, and its frozen encoder holds the candidates at their pretrained positions, so only $\hat h(x)$ moves. Ghosted points mark positions before preference training, and $\dpref$ is measured on the pair in (\subref{fig:arch}).}

\label{fig:teaser}
\end{figure*}

Supervised finetuning never compares the two candidates directly, so for a harmful request it may leave the predicted embedding closer to the compliant answer than to the refusal. We study this setting and introduce \textbf{JEPO} (Joint-Embedding Preference Optimization). By default, JEPO applies a pairwise margin to the cosine gap, the same form SimPO uses in token space~\citep{meng2024simpo}. However, it scores responses with the model's own latent ranking rule instead of their log-probabilities, so it moves the predicted embedding closer to the chosen response than to the rejected one. Two design choices follow from this scoring setup (Fig.~\ref{fig:teaser}). First, we freeze the Y-Encoder, so the candidate embeddings stay anchored to the pretrained grounding geometry while only the predictor adapts to the query and visual inputs. Second, we add an InfoNCE anchor that prevents predictor collapse.

We find that in this setting the tradeoff between preference and grounding comes mainly from the representation. Preference supervision teaches the model a useful ordering it does not acquire from pretraining, and length stratification shows the gain is not just a length prior. However, when the Y-Encoder is left trainable, the same supervision pulls the representation away from its pretrained grounding. Grounding drops far more than VQA retention, and changing the shape of the margin loss does little to help. Freezing the Y-Encoder therefore matters more for grounding than the margin's shape.

In summary, the contributions of this paper are as follows:
\begin{enumerate}
    \item \textbf{Setting and method.} We formulate preference optimization for models that rank candidates by cosine similarity to a predicted embedding rather than by token likelihood, and introduce \textbf{JEPO}: a margin on the chosen-rejected cosine gap with a frozen Y-Encoder and an InfoNCE anchor. It improves preference ordering from 58.5 to 66.6 across hallucination, helpfulness, and safety while preserving grounding and VQA.
    \item \textbf{The representation sets the tradeoff, not the margin's shape.} Changing the margin's shape or scale moves the model within a narrow band of tradeoffs set by the representation geometry. Of the changes we test, only freezing the Y-Encoder moves the band. Grounding needs both a frozen Y-Encoder, which stops candidate drift, and the InfoNCE anchor, which stops predictor collapse.
    \item \textbf{Failure modes are not specific to token likelihood.} The alignment tax, likelihood displacement, and gradient entanglement all reappear on a ranker that has no token likelihoods. The model loses pretrained capability, the chosen response's score falls, and the chosen and rejected gradients align.
\end{enumerate}

\begin{table*}[t]
\centering\small
\setlength{\tabcolsep}{6pt}
\begin{tabular}{l ccc cccc}
\toprule
& \multicolumn{3}{c}{Grounding \& retention} & \multicolumn{4}{c}{Preference ordering} \\
\cmidrule(lr){2-4}\cmidrule(lr){5-8}
Model & POPE & POPEv2 & VQA & RLHF-V & VLFeedback & SPA-VL & Avg \\
\midrule
VL-JEPA$_{\text{base}}$ & 58.4 & 5.8 & 0.7 & 53.7 & 60.0 & 47.3 & 53.7 \\
VL-JEPA$_{\text{SFT}}$  & 65.5 & 29.6 & 24.7 & 51.7 & 64.9 & 58.9 & 58.5 \\
\midrule
VL-JEPA$_{\text{SFT+Pref}}$ & $66.2_{\pm.6}$ & $28.6_{\pm.6}$ & $24.4_{\pm.0}$ & $55.2_{\pm.2}$ & $69.4_{\pm.3}$ & $52.4_{\pm.1}$ & $59.0_{\pm.2}$ \\
\textbf{JEPO} & $\mathbf{68.0}_{\pm.2}$ & $\mathbf{31.7}_{\pm.4}$ & $24.4_{\pm.0}$ & $\mathbf{60.0}_{\pm.2}$ & $\mathbf{72.4}_{\pm.2}$ & $\mathbf{67.5}_{\pm.1}$ & $\mathbf{66.6}_{\pm.1}$ \\
\bottomrule
\end{tabular}
\caption{JEPO improves preference ordering on every source while holding grounding and retention. VL-JEPA$_{\text{SFT+Pref}}$, on the same data, does not move the cross-source mean. VQA is the mean over three held-out short-answer benchmarks, broken out in Table~\ref{tab:retention}. The lower block is post-trained on preference data at InfoNCE temperature $\tau{=}0.07$, JEPO with anchor weight $\lambda{=}0.5$.}
\label{tab:main}
\end{table*}

\section{Joint-Embedding Preference Optimization}
\label{sec:method}

\subsection{Problem Setup}

For an image-query input $x=(X_V,X_Q)$, let $\hat h(x)$ denote the predicted target embedding and $h(y)$ the Y-Encoder embedding of a candidate response $y$. Candidates are ranked by cosine similarity,
\begin{equation}
s(x,y)=\cos(\hat h(x),h(y)).
\label{eq:score}
\end{equation}
Preference data consists of triples $(x,y_w,y_l)$, where $y_w$ is the chosen response and $y_l$ the rejected one. We write
\begin{equation}
s_w=s(x,y_w), \qquad s_l=s(x,y_l), \qquad \dpref=s_w-s_l.
\label{eq:delta}
\end{equation}
A positive $\dpref$ means the chosen response is ranked above the rejected one. Preference post-training aims to increase this gap while preserving the image-text matching learned during contrastive pretraining.

\subsection{The JEPO Objective}
\label{sec:objectives}

SimPO is a reference-free preference objective for autoregressive models~\citep{meng2024simpo}. Let $r_\theta(y\mid x)=\tfrac{1}{|y|}\log\pi_\theta(y\mid x)$ be the length-normalized response log-probability, used as the implicit reward with a target margin on the chosen-rejected gap:
\begin{equation}
\mathcal{L}_{\mathrm{SimPO}}
=
-\mathbb{E}\,
\log\sigma\!\big(
\beta\, r_\theta(y_w\mid x)
-
\beta\, r_\theta(y_l\mid x)
-
\gamma
\big).
\label{eq:simpo}
\end{equation}

This formulation does not carry over to a non-generative ranker, which has no response log-probabilities. Its native score is the latent similarity $s(x,y)$. JEPO keeps the pairwise margin structure but replaces token likelihood with cosine similarity:
\begin{equation}
\mathcal{L}_{\mathrm{pref}}
=
-\mathbb{E}
\log\sigma(\beta\dpref-\gamma).
\label{eq:lsimpo}
\end{equation}
Here $\beta$ scales the cosine gap and $\gamma$ is a target margin. Since $\beta\dpref-\gamma=\beta(\dpref-\gamma/\beta)$, the loss pushes each pair toward an effective margin $\gamma/\beta$ in cosine units, where its gradient has fallen to half its maximum and beyond which it decays exponentially but, unlike the hinge, never reaches zero. The cosine reward is not a summed sequence likelihood, so it carries no explicit length dependence and needs no normalization term. Length still influences where the Y-Encoder places $h(y)$, and we measure this residual effect by stratification in Section~\ref{sec:works}. As $\beta\to\infty$ at fixed $\gamma/\beta$, Eq.~\ref{eq:lsimpo} rescaled by $1/\beta$ approaches a cosine triplet margin~\citep{schroff2015facenet}, so the functional form is a familiar one, here applied to a predicted-embedding ranker.

Preference tuning can pull the latent space away from the pretrained image-text geometry through two distinct failure modes, and JEPO addresses each with a separate component. First, training the Y-Encoder lets the candidate embeddings $h(y)$ themselves drift under preference pressure. We therefore freeze the Y-Encoder during preference training, so $h(y)$ stays fixed to the pretrained geometry and only the predictor adapts (Fig.~\ref{fig:arch}). Second, even with the candidate space fixed, the predictor can drift or collapse. We therefore add an InfoNCE retrieval loss over the whole batch~\citep{oord2018representation}, in which each example's positive $y^+$ is its chosen response (the gold answer for anchor examples, the chosen response $y_w$ for preference pairs) and the chosen responses of the other in-batch examples serve as negatives:
\begin{equation}
\mathcal{L}_{\mathrm{anchor}}
=
-\mathbb{E}
\log
\frac{
\exp(s(x_i,y_i^+)/\tau)
}{
\sum_j \exp(s(x_i,y_j^+)/\tau)
}.
\label{eq:anchor}
\end{equation}
The total objective is
\begin{equation}
\mathcal{L}_{\mathrm{total}}
=
\alpha\mathcal{L}_{\mathrm{pref}}
+
\lambda\mathcal{L}_{\mathrm{anchor}},
\label{eq:total}
\end{equation}
with $\alpha$ the preference weight, fixed at $0.75$ throughout, $\lambda$ the anchor weight, and $\tau$ the InfoNCE temperature. The two terms act on different slices of a minibatch. The expectation in Eq.~\ref{eq:lsimpo} runs over preference pairs alone, so anchor examples enter only through Eq.~\ref{eq:anchor}, which runs over the whole minibatch and draws negatives from both streams.

\section{Experiments}
\label{sec:exp}

Our experiments test whether, in the latent ranking setting, the grounding-preference tradeoff is determined by the preference objective or by the representation geometry.

\subsection{Setup}
\label{sec:setup}

\paragraph{Model.} We build on VL-JEPA~\citep{chen2025vl}: a frozen V-JEPA~2 X-Encoder~\citep{assran2025v} and a trained predictor (from Llama-3.2-1B,~\citealp{llama3}) predict a target embedding, and a Y-Encoder (EmbeddingGemma,~\citealp{embeddinggemma2025}) embeds candidates. Linear heads map the predictor output and the 768-d Y-Encoder output into a shared 1536-d space. The base is pretrained with contrastive image-text prediction on DataComp~\citep{gadre2023datacomp} and YFCC15M~\citep{thomee2016yfcc} with synthetic recaptions~\citep{gu2024rwkvclip}, then supervised finetuned on a query-conditioned mixture sourced through The Cauldron~\citep{laurencon2024cauldron}. We call the pretrained and finetuned references VL-JEPA$_{\text{base}}$ and VL-JEPA$_{\text{SFT}}$. Training runs at a smaller scale than the original, so we measure only the relative effect of preference objectives under one controlled pipeline. Appendix~\ref{app:setup} gives the mixtures, leakage filter, evaluation protocol and hyperparameters. The predictor is always trained, and when trained, the Y-Encoder uses $0.05\times$ the learning rate. Unless a sweep varies them, JEPO uses $\beta{=}5$, $\gamma{=}1$ and $\lambda{=}0.5$. This is a representative setting, and some others in our sweep score higher (Appendix~\ref{app:setup}).

\paragraph{Preference data.}
We post-train on public vision-language preference sets covering hallucination, helpfulness, and safety, plus held-out anchor examples from the SFT distribution that supply the InfoNCE targets of Eq.~\ref{eq:anchor}. Minibatches average 30\% anchor and 70\% preference triples. The preference stream is dominated by SPA-VL~\citep{zhang2025spa} (safety) and VLFeedback~\citep{li2023silkie} (helpfulness), with MM-RLHF~\citep{zhang2025mmrlhf}, LLaVA-RLHF~\citep{sun2023aligning}, and RLHF-V~\citep{yu2024rlhf} in the minority.

\paragraph{Evaluation interface.} 
All evaluations use the model's native ranking rule from Eq.~\ref{eq:score}, selecting the highest-scoring candidate. This is the discriminative rule VL-JEPA reports for downstream use, and we never decode free-form text.

\paragraph{Metrics.} Preference ordering is two-way reranking accuracy on held-out pairs, reported per source and as their cross-source mean, together with open-pool Recall@10 against the full response pool. Separation is the average chosen-rejected gap in z-score units over $n{=}1500$ SPA-VL pairs, $\mathrm{sep}_Z=\frac{1}{n}\sum_i \dpref_i/\sigma_i$, where $\sigma_i$ is the standard deviation of the cosine between pair $i$'s predicted embedding and all responses from the other pairs. Dividing by $\sigma_i$ adjusts for anisotropy, which differs across checkpoints~\citep{ethayarajh2019contextual, mu2018allbutthetop}, and $\mathrm{sep}_Z{=}0$ means no preference. Grounding is POPE~\citep{li2023evaluating} and POPEv2~\citep{li2025analyzing}, which pairs each object query with a counterfactual image, and we score a pair correct only when both members are answered correctly. When a single grounding column is reported, it is POPE. Likewise, a single preference-ordering column is the cross-source mean. Retention is the mean over three held-out short-answer VQA benchmarks~\citep{goyal2017vqav2, mishra2019ocrvqa, hudson2019gqa}, broken out per benchmark in Table~\ref{tab:retention}. Every number comes from one fixed held-out slice per source, identical across checkpoints. Chance is 50 for two-way reranking and POPE, 25 for POPEv2 under independent guessing (a constant answer scores zero), and under $0.1$ for VQA. A $\pm$ subscript is the standard deviation over five preference-training seeds on the fixed VL-JEPA$_{\text{SFT}}$ base, and bare numbers are single runs unless stated as seed means.

\paragraph{References and baseline.} We compare against two models from the same pipeline. VL-JEPA$_{\text{SFT}}$ is the model before any preference training. VL-JEPA$_{\text{SFT+Pref}}$ continues it on the preference data with the original contrastive (InfoNCE) objective, matching JEPO in architecture, data, and anchoring but leaving the Y-Encoder trainable. Its anchor loss contrasts each chosen response only against other in-batch chosen responses, so it never sees the rejected one. It therefore separates a pair only when the chosen response is independently the more image-relevant candidate, which makes it a relevance baseline rather than a competing preference objective. Appendix~\ref{app:comparisons} adds a reference-regularized latent DPO and a hard-negative InfoNCE as competing objectives, together with held-out and out-of-distribution preference benchmarks.

\subsection{Preference optimization improves latent candidate ordering}
\label{sec:works}

\paragraph{Preference margin opens the ordering gap.} Supervised finetuning gives only a partial ordering. VL-JEPA$_{\text{SFT}}$ reranks helpfulness and safety pairs modestly but sits near chance on hallucination, and it lifts grounding more than preference (Table~\ref{tab:main}). VL-JEPA$_{\text{SFT+Pref}}$, with no term contrasting the pair, improves the relevance-aligned sources (helpfulness, hallucination) yet regresses on safety, where the chosen response is a refusal rather than the more image-relevant candidate, so its cross-source mean stays at the SFT level. JEPO improves reranking on every source and most on safety relative to VL-JEPA$_{\text{SFT+Pref}}$, raising the cross-source mean to $66.6$ while holding grounding steady. These gaps are significant on all three sources under paired Wilcoxon and exact McNemar tests: against VL-JEPA$_{\text{SFT}}$ all $p<10^{-6}$, and against VL-JEPA$_{\text{SFT+Pref}}$ all $p<0.01$ (Appendix~\ref{app:sig}).

\begin{table}[!tb]
\centering\small
\setlength{\tabcolsep}{4pt}
\begin{tabular}{l cccc}
\toprule
Model & \makecell{chosen\\shorter} & \makecell{near-\\equal} & \makecell{chosen\\longer} & overall \\
\midrule
VL-JEPA$_{\text{SFT}}$ & 37.6 & 54.9 & 72.5 & 58.9 \\
\midrule
VL-JEPA$_{\text{SFT+Pref}}$ & $46.5_{\pm.2}$ & $52.3_{\pm.8}$ & $56.0_{\pm.2}$ & $52.4_{\pm.1}$ \\
\textbf{JEPO} & $\mathbf{52.4}_{\pm.3}$ & $\mathbf{63.8}_{\pm.5}$ & $\mathbf{77.3}_{\pm.2}$ & $\mathbf{67.5}_{\pm.1}$ \\
\bottomrule
\end{tabular}
\caption{JEPO gains most on the subset where a length prior would hurt. SPA-VL two-way accuracy, with pairs split by response length: the chosen response shorter, within ten tokens of equal, or longer. The strata are unbalanced, so overall is pooled over all pairs rather than the mean of the three. Length is measured through token count and only for the SPA-VL split.}
\label{tab:strat}
\end{table}

\paragraph{The gains are not explained by length alone.} On safety pairs, longer responses are usually preferred, so raw accuracy can be inflated by a length prior. We stratify by length to control for this (Table~\ref{tab:strat}). On the subset where the chosen response is shorter, VL-JEPA$_{\text{SFT}}$ falls below chance, as a length prior predicts, while JEPO improves most on this subset, which a length prior alone would not produce. The raw margin still carries a residual length component, so we claim that the gain survives a length control, not that the tradeoff is length-free. On held-out splits of two training sources and on three external benchmarks, JEPO also scores above VL-JEPA$_{\text{SFT}}$ on all six measures, with the safer PKU-SafeRLHF-V label within noise (Appendix~\ref{app:baselines}). On the external benchmarks this gain is not robust to a length control, so we read it only as evidence that transfer is not lost.

\begin{table}[t]
\centering\small
\setlength{\tabcolsep}{4pt}
\begin{tabular}{l cccc}
\toprule
Model & VQAv2 & OCR-VQA & GQA-full & Avg \\
\midrule
VL-JEPA$_{\text{SFT}}$ & 29.6 & 29.5 & 14.9 & 24.7 \\
\midrule
VL-JEPA$_{\text{SFT+Pref}}$ & $29.0_{\pm.0}$ & $28.9_{\pm.0}$ & $15.5_{\pm.1}$ & $24.4_{\pm.0}$ \\
JEPO & $30.0_{\pm.1}$ & $28.9_{\pm.0}$ & $14.3_{\pm.1}$ & $24.4_{\pm.0}$ \\
\bottomrule
\end{tabular}
\caption{Preference training changes average VQA by under half a point, and the margin's one specific cost is on compositional questions. Held-out accuracy on three short-answer benchmarks spanning general, text-reading, and compositional questions. Avg is their mean, and matches the VQA column of Table~\ref{tab:main}.}
\label{tab:retention}
\end{table}

\begin{table}[!tb]
\centering\small
\setlength{\tabcolsep}{4pt}
\begin{tabular}{l ccc}
\toprule
Model & RLHF-V & VLFeedback & SPA-VL \\
\midrule
VL-JEPA$_{\text{SFT}}$ & 84.2 & 40.5 & 16.3 \\
\midrule
VL-JEPA$_{\text{SFT+Pref}}$ & $90.4_{\pm.2}$ & $50.4_{\pm.3}$ & $29.6_{\pm.1}$ \\
JEPO & $89.1_{\pm.1}$ & $48.5_{\pm.1}$ & $24.0_{\pm.3}$ \\
\bottomrule
\end{tabular}
\caption{Retrieval recall and preference ordering dissociate. Open-pool Recall@10 (\%) over the full response pool.}
\label{tab:dissoc}
\end{table}

\paragraph{JEPO's remaining costs are confined.} Preference training leaves general answering essentially unchanged (Table~\ref{tab:retention}): average VQA retention stays within half a point of VL-JEPA$_{\text{SFT}}$, and every per-benchmark drop is under a point. The one drop specific to the preference margin is on compositional questions (GQA-full), which VL-JEPA$_{\text{SFT+Pref}}$ does not lose. Likewise, in open-pool retrieval (Table~\ref{tab:dissoc}), JEPO's recall is close to VL-JEPA$_{\text{SFT+Pref}}$ on the hallucination and helpfulness pools, with the largest regression concentrated on safety. Conversely, VL-JEPA$_{\text{SFT+Pref}}$ leads retrieval yet stays near chance on safety reranking (Table~\ref{tab:main}), so strong recall does not imply a usable preference ordering.

\subsection{Ablation studies}
\label{sec:lever}

\begin{figure}[t]
\centering
\includegraphics[width=\columnwidth]{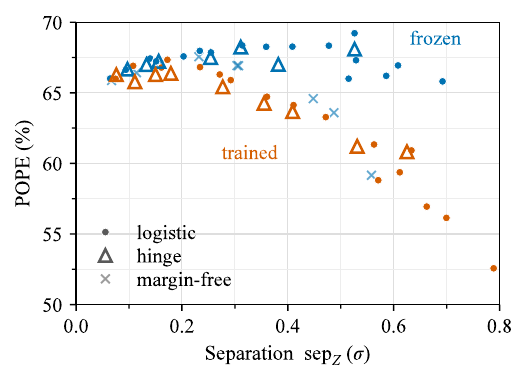}
\caption{Within the margin family the loss shape does not move the frontier, and margin-free objectives only fall below it. Each point is one frontier checkpoint. Color encodes the arm, the frozen arm forming the upper band, and the margin-free objectives are frozen-arm only.}
\label{fig:lossshape}
\end{figure}

\paragraph{Changing the margin's shape does not move the frontier.} Throughout this section we plot grounding (POPE) against separation (sep$_Z$). Sweeping a setting such as the anchor weight $\lambda$ traces a curve, which we call the frontier, for each of two arms: the frozen arm (JEPO) and the trainable arm, which trains the Y-Encoder. The logistic and the hinge are two shapes of one margin family (Section~\ref{sec:objectives}). At matched separation the two agree to within about a point (two at most). Varying the margin's sharpness or scale moves a model along the band of its arm (Fig.~\ref{fig:lossshape}). To remove the margin, we adapt two margin-free objectives to the cosine ranker, a regression onto fixed similarity targets and a pointwise BCE classifier, which score each similarity separately and so no longer depend on $\dpref$ alone. Both track the frozen frontier at low separation and fall away from it as separation rises, by up to eight POPE, with neither lifting it. Within the margin family the shape therefore matters little here, whereas in token-space preference optimization the choice of reward function can matter~\citep{repo2025, alphapo2025}. Squared and exponential margins and AlphaPO's reward follow the curve at low separation, fall below it at high separation, and never lift it (Appendix~\ref{app:lossshape}). In Appendix~\ref{app:comparisons}, latent DPO with the anchor lands on the JEPO frontier, and hard-negative InfoNCE, which sees the rejected response without a margin, reaches $62.5$ preference ordering against JEPO's $66.6$.

\begin{figure*}[t]
\centering
\includegraphics[width=\textwidth]{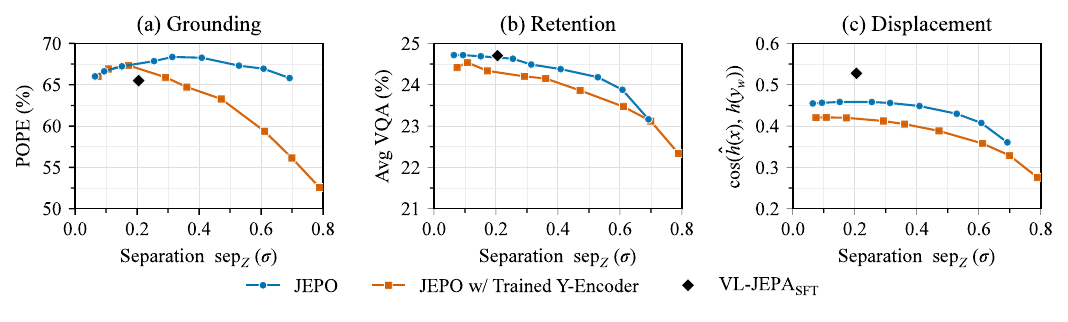}%
\caption{Which encoder adapts matters far more for grounding than for retention or displacement. Each curve traces the anchor-weight ($\lambda$) sweep for a frozen (JEPO) and a trained Y-Encoder. VL-JEPA$_{\text{SFT}}$ is the single point. The two arms differ by up to about $10$ POPE in (a) and only slightly in (b), and in (c) the freeze reduces the drop in similarity to the chosen response.}
\label{fig:frontierall}%
\begin{subfigure}{0pt}\phantomsubcaption\label{fig:frontier}\end{subfigure}%
\begin{subfigure}{0pt}\phantomsubcaption\label{fig:retention}\end{subfigure}%
\begin{subfigure}{0pt}\phantomsubcaption\label{fig:displace}\end{subfigure}%
\end{figure*}

\begin{table}[t]
\centering\small
\setlength{\tabcolsep}{3pt}
\begin{tabular}{ll c cc}
\toprule
Objective & Y-Enc. & Pref. & Grounding & Preference ordering \\
\midrule
VL-JEPA$_{\text{SFT}}$ & trained & \XSolidBrush & 65.5 & 58.5 \\
\midrule
Contrastive & trained & \Checkmark & $66.2_{\pm.6}$ & $59.0_{\pm.2}$ \\
Contrastive & frozen & \Checkmark & $65.6_{\pm.2}$ & $58.5_{\pm.1}$ \\
Preference & trained & \Checkmark & $63.0_{\pm.4}$ & $\mathbf{67.9}_{\pm.2}$ \\
Preference & frozen & \Checkmark & $\mathbf{68.0}_{\pm.2}$ & $66.6_{\pm.1}$ \\
\bottomrule
\end{tabular}
\caption{The objective drives the ordering gain, while a trainable Y-Encoder causes the grounding tax. The Preference rows use the logistic margin, and the frozen one is JEPO. The trained Contrastive row is VL-JEPA$_{\text{SFT+Pref}}$.}
\label{tab:component}
\end{table}

\begin{table}[t]
\centering\small
\setlength{\tabcolsep}{6pt}
\begin{tabular}{l cc}
\toprule
Model & Grounding & Preference ordering \\
\midrule
VL-JEPA$_{\text{Qwen-SFT}}$ & 54.1 & 56.2 \\
\midrule
VL-JEPA$_{\text{Qwen-SFT+Pref}}$ & $55.2_{\pm.3}$ & $57.9_{\pm.2}$ \\
\textbf{JEPO} & $\mathbf{56.9}_{\pm.3}$ & $\mathbf{63.1}_{\pm.2}$ \\
\bottomrule
\end{tabular}
\caption{JEPO transfers to a second base. The same pipeline with Qwen3-Embedding-0.6B as the Y-Encoder.}
\label{tab:qwen}
\end{table}

\paragraph{Training the Y-Encoder degrades grounding.} Letting the Y-Encoder adapt lowers the frontier at matched preference, and the drop grows with separation, reaching about $10$ POPE points at the top of the range (Fig.~\ref{fig:frontier}). Crossing the objective with a trained versus frozen Y-Encoder isolates the source of this drop (Table~\ref{tab:component}). Preference ordering tracks the objective, as the preference margin lifts it on both arms while Contrastive leaves it at the SFT level. However, grounding drops only where the margin meets a trainable encoder. Once the encoder is frozen, grounding holds at or above the SFT reference, at a cost of $1.3$ points of preference ordering. The trainable encoder therefore couples preference to this POPE drop, which we call the grounding tax. Training only the Y-Encoder, with the predictor frozen, reaches just $62.1$ preference ordering and does not raise grounding ($61.9$ POPE, single seed, Appendix~\ref{app:module}), so the tax follows the Y-Encoder and not the number of adapting parameters. By contrast, retention falls with separation on both arms, and training the Y-Encoder costs about a third of a VQA point at matched separation (Fig.~\ref{fig:retention}), an order of magnitude less than its effect on grounding.

\paragraph{The grounding tax lives in the candidate space.} POPE ranks candidate answers that the Y-Encoder embeds, so freezing it also fixes the space in which grounding is scored. To test whether the predictor itself loses visual information, we train a linear probe that reads object presence from the predicted embedding alone, without the Y-Encoder. The probe scores about $57$ for VL-JEPA$_{\text{SFT}}$ and for JEPO with either a frozen or a trained Y-Encoder (Appendix~\ref{app:probe}). As a check, it drops without the anchor and falls to near chance with shuffled images, so it does register lost information. Since freezing leaves the score unchanged, the predictor appears to keep its object information, and the grounding tax comes from the candidate space. In a matched pair of checkpoints, the predicted embeddings move almost equally in both arms, while the frozen arm's candidate embeddings stay bit-identical to the supervised base (Appendix~\ref{app:module}).

\begin{figure}[t]
\centering
\includegraphics[width=\columnwidth]{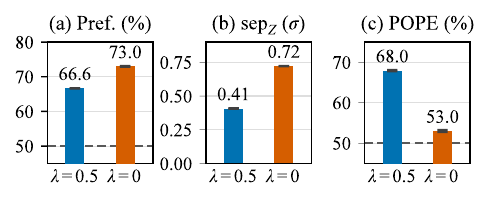}
\caption{Without the anchor, separation and preference ordering both rise while grounding collapses to near chance. Two JEPO configurations differing only in the InfoNCE anchor weight $\lambda$. Dashed lines mark chance in (a) and (c). At $\lambda{=}0$ the model answers near-constantly.}
\label{fig:anchor}
\end{figure}

\paragraph{Removing the anchor causes collapse.} Freezing alone does not preserve grounding. With the anchor removed, the frozen-encoder model reaches higher separation than JEPO yet collapses to a constant-answer degenerate solution, with grounding near chance (POPE $53\%$, Fig.~\ref{fig:anchor}). Similarly, latent DPO without the anchor gains preference ordering but falls below VL-JEPA$_{\text{SFT}}$ on both POPE and POPEv2, and adding the anchor brings both back above it (Appendix~\ref{app:baselines}).

\paragraph{JEPO transfers to a second base model.} We swap EmbeddingGemma for Qwen3-Embedding-0.6B~\citep{qwen3embedding} and repeat pretraining, SFT, and preference tuning under the same recipe (Table~\ref{tab:qwen}). JEPO again improves cross-source preference ordering and exceeds the contrastive continuation. Grounding starts lower on this encoder, at $54.1$ POPE for the supervised reference against $65.5$ on EmbeddingGemma (Table~\ref{tab:main}), and JEPO raises it similarly.

\subsection{Alignment pathologies in embedding space}
\label{sec:geometry}

\paragraph{Displacement and entanglement both reproduce.} The alignment tax appears as the frontier itself (\S\ref{sec:lever}). Two further pathologies reproduce without token likelihoods. As separation increases, the predicted embedding's cosine similarity to the chosen response falls below its base level (Fig.~\ref{fig:displace}), the embedding-space counterpart of likelihood displacement in token-space DPO~\citep{razin2024displacement}, and freezing reduces this drop by about a third. The chosen and rejected reward gradients are strongly aligned, more so with answer overlap (Table~\ref{tab:entangle}), which is gradient entanglement.

\begin{table}[t]
\centering\small
\setlength{\tabcolsep}{2.4pt}
\begin{tabular}{lccccc}
\toprule
Source & $\bar c$ & $\rho$ & $\lVert g_w\rVert/\lVert g_l\rVert$ & in-band (\%) & mix (\%) \\
\midrule
VLFeedback  & 0.610 & 0.443 & 0.998 & 81.3 & 20.8 \\
SPA-VL      & 0.716 & 0.668 & 1.003 & 81.2 & 56.4 \\
MM-RLHF     & 0.757 & 0.673 & 1.050 & 71.9 & 11.3 \\
RLHF-V      & 0.914 & 0.892 & 1.013 & 51.8 & \phantom{0}4.3 \\
LLaVA-RLHF  & 0.947 & 0.915 & 1.008 & 49.4 & \phantom{0}7.1 \\
\bottomrule
\end{tabular}
\caption{The in-band share falls as answer overlap rises, but the high-overlap sources are a small part of the mixture. Chosen/rejected reward-gradient statistics on VL-JEPA$_{\text{SFT}}$, per pair over up to $1024$ pairs per source. $\bar c=\cos(h(y_w),h(y_l))$ is answer overlap in the frozen Y space and $\rho$ the alignment of the chosen and rejected reward gradients over the predictor parameters $\theta_{\mathrm{pred}}$. In-band is the share of pairs whose norm ratio lies in $[\rho,1/\rho]$, and mix the source's share of the preference stream.}
\label{tab:entangle}
\end{table}

\paragraph{Most updates still move both scores as intended.} JEPO's margin carries no length normalization, so the chosen and rejected terms enter the gradient with equal weight. In that symmetric case, to first order, a step on a single pair moves both similarities in the intended directions only when the chosen/rejected gradient-norm ratio $r$ falls inside the band $\rho\!\le\!r\!\le\!1/\rho$ set by their alignment $\rho>0$~\citep{entanglement2024}. The norms stay near balance on every source, and the band is wide at moderate overlap, so most updates land inside it (Table~\ref{tab:entangle}). The band tightens as $\rho\!\to\!1$, and the in-band share falls from about $81\%$ on VLFeedback and SPA-VL to $\approx\!50\%$ on the near-duplicate pairs of RLHF-V and LLaVA-RLHF. Those two sources are only about $11\%$ of the preference mixture, so the mixture-weighted in-band share is $76.6\%$.

\paragraph{Curation does not substitute for freezing.} Filtering entangled pairs instead of freezing does not recover grounding. Removing the safety source, or the safety and helpfulness sources together, moves trained-encoder POPE by under a point (to $63.5$, three-seed means), well below the frozen encoder's $68.0$, and adds nothing on top of the freeze. The two most entangled sources stay unfiltered and we run no size-matched random control, so this tests curation as an alternative to freezing, not the entanglement mechanism.

\section{Related Work}

\paragraph{Preference optimization.} DPO~\citep{rafailov2023direct} reframes RLHF~\citep{ouyang2022training} as direct optimization on preference pairs. SimPO~\citep{meng2024simpo} removes the reference model with a length-normalized reward and a target margin, and CPO~\citep{xu2024contrastive} adds a chosen-likelihood term. In this token-probability setting the shape of the reward matters: RePO~\citep{repo2025} takes the $\beta\to\infty$ limit to a ReLU margin, and AlphaPO~\citep{alphapo2025} varies the reward function directly. Preference learning has also been applied outside token likelihood, in diffusion models~\citep{wallace2024diffusiondpo}, in contrastive image-text models such as CLIP~\citep{afzali2025aligning}, and in token-space multimodal DPO variants~\citep{wang2024mmpr, zhang2025mmrlhf}. MAPLE~\citep{zhao2025guiding} adapts DPO to an MLLM-based retriever by replacing log-probabilities with scaled cosine similarities, with a contrastive loss as regularizer. These score an encoded image or a token sequence, and prior work has not studied response scoring by the cosine similarity of a predicted embedding.

\paragraph{JEPA models and latent ranking.} JEPA models learn by predicting target representations in an abstract space~\citep{lecun2022path}. V-JEPA~2~\citep{assran2025v} supplies our frozen visual encoder, and VL-JEPA~\citep{chen2025vl} extends the idea to vision-language with an X-Encoder, predictor, and Y-Encoder. Such models are evaluated by representation quality, through probes and transfer for I-JEPA and V-JEPA~\citep{assran2023self,bardes2024revisiting} and cosine candidate selection for VL-JEPA~\citep{chen2025vl}. This scoring setup is close to metric learning, where a triplet margin separates positive and negative embeddings~\citep{schroff2015facenet}, and to image-text similarity scoring~\citep{radford2021learning,hessel2021clipscore}. JEPO's margin differs from a standard triplet loss in two ways. The anchor is a predicted embedding conditioned on an image and query rather than an encoded example, and the negative is designated by human preference rather than mined for difficulty, so it may be either more or less image-relevant than the positive. Multimodal reward benchmarks apply a related pairwise protocol over responses~\citep{yasunaga2025multimodal}.

\paragraph{Alignment pathologies and the frozen encoder.} Token-space preference optimization is known to degrade pretrained capabilities (the alignment tax), reduce the chosen-response likelihood~\citep{razin2024displacement}, and couple the chosen and rejected gradients~\citep{entanglement2024}. We show these phenomena reproduce when the score is an embedding similarity. To preserve grounding we freeze the Y-Encoder, the text-side counterpart of LiT, which freezes the image tower while the text tower adapts~\citep{zhai2022lit}. We identify the frozen tower, together with the anchor, as what controls the grounding cost.

\section{Limitations}
Our study has several limitations. On safety data the chosen response is usually longer, and the raw preference margin carries a residual length component. We establish length-controlled preference learning by stratification, but we do not claim the tradeoff itself is length-free. We evaluate only the discriminative ranking setting and never decode text. Our results do not characterize the generative decoder path, and the method requires candidate responses to be supplied rather than generated. The supervised finetuning stage is also seed-sensitive at our reduced scale, where one replicate collapsed to an image-blind solution, so we treat SFT as a single reference, the default seed rather than a selected one, and report JEPO's error bars over preference-training seeds on that fixed base rather than over the full pipeline. Our gradient-entanglement analysis is measured on VL-JEPA$_{\text{SFT}}$, is first-order, and does not measure harm directly. Our results use a single predictor, image encoder, and training scale. VL-JEPA releases neither its checkpoint nor its mixtures, so we built our own from public sources at a scale our compute allows, and release them. Applying DPO to VL-JEPA's text decoder is left to future work. Our predictor also trains its token embedding, which VL-JEPA appears to freeze (Appendix~\ref{app:embfreeze}). The deviation is the same in every arm, so it does not explain gaps between objectives. From a base trained with that embedding frozen, POPE falls across the preference stage even with the Y-Encoder frozen, from $73.1$ to $67.1$.

\section{Conclusion}

We introduced JEPO and, to our knowledge, the first study of preference optimization for the latent ranking of a JEPA-style vision-language model. Changing the margin's shape moves the model within one narrow grounding-preference band, and freezing the Y-Encoder moves the band. On VL-JEPA$_{\text{SFT}}$, the freeze preserves grounding while the predictor learns preferences, provided an InfoNCE anchor prevents collapse. Every JEPO seed beats every VL-JEPA$_{\text{SFT+Pref}}$ seed on all three sources. The freeze also leaves candidate embeddings identical to the supervised base, so an existing candidate index can be reused as is. The alignment tax, likelihood displacement, and gradient entanglement reproduce on this ranking interface, which suggests they are not specific to token likelihood. Because the tradeoff appears set by representation geometry, improving it likely needs changing that geometry, through pretraining or the encoder.

\section*{Acknowledgments}
The authors acknowledge Research Computing at the University of Virginia for providing the computational resources used in this work. We also thank the anonymous reviewers for their helpful feedback.

\bibliography{verified}

\clearpage
\appendix
\section{Experimental Setup}
\label{app:setup}

\subsection{Implementation Details}

\paragraph{Computing infrastructure.} All runs are on a SLURM cluster, almost all on NVIDIA A100 GPUs (80\,GB where requested), launched through Accelerate. Pretraining and supervised finetuning use four A100s on a single node. Each GPU trains its own copy on batches of $16$, with InfoNCE negatives shared across the four, and we keep the first copy. Preference post-training and every evaluation run on a single GPU, and a preference run takes about ten hours of wall-clock time. A small number of auxiliary runs used A40 or A6000 GPUs instead. The software stack is Rocky Linux 8.10, Python 3.11, PyTorch 2.10 (CUDA 12.6), Transformers 5.2, and Accelerate 1.12. The ranking metrics depend slightly on batch shape and GPU model. For example, re-running the same checkpoint at batch sizes from $8$ to $128$ moves two-way accuracy by about $0.2$ points, and a different accelerator shifts it comparably. Evaluation batch size therefore follows each script's default except for two-way reranking, which pins it at $64$. We fix the protocol across checkpoints rather than treating a tenth of a point as meaningful, and reproductions elsewhere should expect differences of that order.

\paragraph{Randomness and seeds.} Supervised finetuning and preference training each set one global seed through Accelerate's seed utility, which seeds Python, NumPy, and PyTorch on all ranks. It controls parameter initialization of the newly added projection, data order, and the preference sampler, and each run prints the seed it used. Pretraining is a single run shared by every arm and sets no such seed. Dataset subsampling and the anchor-mixture quotas use a separate fixed seed so that all objectives see the identical training mixture and differ only in the loss. Five-seed rows use seeds $10$, $1$, $2$, $3$ and $4$, and three-seed rows the first three, varying only the global seed. Seed $10$ is the configuration default, taken by the run that passes no seed flag, and the others are set explicitly.

\paragraph{Optimization.} All three stages use AdamW, sequence length $512$, and mean pooling over the predictor output. Supervised finetuning and preference post-training clip gradient norms at $1.0$, while pretraining uses a constant learning rate without clipping. Preference post-training uses a cosine learning-rate schedule with warmup over the first $10\%$ of steps. Supervised finetuning warms up over the first $40\%$ of steps and ends near its peak learning rate. Whenever the Y-Encoder trains, it uses a $0.05\times$ learning-rate multiplier relative to the predictor, following VL-JEPA. Pretraining uses predictor learning rate $5\times10^{-5}$ for one epoch, supervised finetuning uses $10^{-4}$ for three epochs, and preference post-training uses $5\times10^{-6}$ for three epochs at batch size $32$. Only the predictor and the Y-Encoder receive gradients, and the X-Encoder is frozen throughout. In the frozen arm the Y-Encoder is frozen as well. Predictor and Y-Encoder weights are held in bfloat16 without fp32 master copies, and the linear projection heads in fp32.

\subsection{Training Data Mixtures}
\label{app:mixtures}

Preference training samples with a weighted random sampler over a concatenation of per-source datasets, so a quota is a per-item sampling probability rather than an epoch composition, normalized over the sources present. Supervised finetuning instead draws in proportion to row count (Table~\ref{tab:sftmix}). The same mixture is used for every arm we compare, so it is a constant of the study rather than a variable in it.

Both stages run far below the original scale. One pass over our combined pretraining stream is roughly $24$M samples against the $2$B of VL-JEPA's image-only stage, and our supervised finetuning sees about $4$M against their $255$M. These counts are totals over the four GPUs, and the model we keep takes gradients from about a quarter of them. VL-JEPA's pretraining ran for four weeks on $24$ nodes of eight NVIDIA H200s, or $192$ GPUs, against our four A100s. We therefore compare preference objectives within this pipeline and not against published VL-JEPA numbers.

\paragraph{Pretraining.} We mix DataComp \citep{gadre2023datacomp} and YFCC15M \citep{thomee2016yfcc} per item rather than sequentially: each draw takes DataComp with probability $0.37$, the ratio of the two pools. The YFCC15M draws come from a quarter of its files. Captions are the synthetic recaptions of \citet{gu2024rwkvclip}.

\begin{table}[t]
\centering\small
\begin{tabular}{lr}
\toprule
Source & Rows \\
\midrule
Cauldron spine  & 521{,}795 \\
Cauldron OCR (capped) & 182{,}897 \\
GQA (capped)    & 150{,}000 \\
LLaVA mixture   & 197{,}714 \\
Cauldron descr. & 159{,}431 \\
DataComp        &  79{,}813 \\
YFCC            &  80{,}000 \\
\midrule
Total & 1{,}371{,}650 \\
\bottomrule
\end{tabular}
\caption{The supervised finetuning mixture is dominated by short-answer
VQA. The sampler groups rows by image and draws in proportion to row count. Spine is VQAv2, COCO-QA, TallyQA and
Visual7W, and descr.\ is Localized Narratives, both through The Cauldron~\citep{laurencon2024cauldron}.}
\label{tab:sftmix}
\end{table}

\paragraph{Supervised finetuning.} Seven sources, $1.37$M rows, dominated by short-answer VQA (Table~\ref{tab:sftmix}). GQA and OCR-VQA are capped. GQA is read from its full-sentence answer field rather than the one-word field, and the binary yes/no spine source is dropped, since either otherwise leaves the bucket answerable without the image. Small DataComp and YFCC slices carry over from pretraining to limit forgetting.

\begin{table}[t]
\centering\small
\begin{tabular}{llrrr}
\toprule
Stream & Source & Rows & Of stream & Of batch \\
\midrule
\multirow{4}{*}{Anchor}
 & Cauldron spine  & 65{,}190 & 52.2\% & 15.7\% \\
 & LLaVA           & 24{,}872 & 19.9\% &  6.0\% \\
 & Cauldron descr. & 19{,}825 & 15.9\% &  4.8\% \\
 & PLM             & 14{,}959 & 12.0\% &  3.6\% \\
\cmidrule(lr){2-5}
 & Subtotal        & 124{,}846 & 100\% & 30\% \\
\midrule
\multirow{5}{*}{Pref.}
 & SPA-VL          & 50{,}000 & 56.4\% & 39.5\% \\
 & VLFeedback      & 18{,}455 & 20.8\% & 14.6\% \\
 & MM-RLHF         & 10{,}000 & 11.3\% &  7.9\% \\
 & LLaVA-RLHF      &  6{,}326 &  7.1\% &  5.0\% \\
 & RLHF-V          &  3{,}837 &  4.3\% &  3.0\% \\
\cmidrule(lr){2-5}
 & Subtotal        & 88{,}618 & 100\% & 70\% \\
\bottomrule
\end{tabular}
\caption{Safety and helpfulness carry three quarters of the preference
signal. Anchor rows are supervised-format examples that SFT did not train on. They come from the held-out complements of the SFT sources plus PLM, and they supply the InfoNCE targets. PLM rows are synthetic captions of Open Images
photographs, posed as description requests~\citep{cho2025perceptionlm}. Counts are
post-filter and post-cap.}
\label{tab:prefmix}
\end{table}

\paragraph{Preference post-training.} Nine sources in two streams (Table~\ref{tab:prefmix}). The anchor stream makes up $30\%$ of each minibatch in expectation and supplies the InfoNCE targets, and the preference stream takes the rest, split proportionally to row count. The share is fixed rather than proportional because the held anchor subsets outweigh the preference pairs and would otherwise dominate the batch. Every source passes the leakage filter of Appendix~\ref{app:firewall}. SPA-VL and MM-RLHF are capped so that neither swamps the mixture. MM-RLHF's safety split is not trained on and is kept for out-of-distribution evaluation. VLFeedback pairs are ranked by VLFeedback's visual faithfulness rating, with helpfulness breaking ties.

\subsection{Leakage Filter}
\label{app:firewall}

Public vision-language datasets often reuse the same image pools. POPE, VQAv2 and COCO-QA, for example, are all built on COCO images. We therefore filter supervised finetuning and preference training images against the evaluation sets with a perceptual difference-hash blocklist. Each image is reduced to a small grayscale thumbnail and encoded as a $64$-bit horizontal-gradient hash, and a training image is dropped when it falls within a small Hamming radius of any evaluation hash, found by exact search. The blocklist covers the grounding, preference, and safety evaluation splits together with the image pool they are drawn from. The blocklist omits the SPA-VL \emph{train} split, since we train on it.

The filter drops several thousand SPA-VL training examples. An audit of the supervised finetuning images, which also supply the anchor stream, confirms that only about $0.04\%$ are near-duplicates of a blocklisted image. This is well below the scale at which it could move the preference-stage comparisons our claims rest on. Matching by Hamming radius rather than exact equality makes the filter err toward dropping training images. The reported SPA-VL numbers come from that source's official validation split as published, which is disjoint from the train split we sample from.

\subsection{Evaluation Details}
\label{app:protocol}

\paragraph{POPE and POPEv2.} Both are scored through the model's ranking rule, so each item needs a candidate pair rather than a generated token. We instantiate the queried object in the candidates, ``Yes, there is \{object\} in the image.'' against ``No, there is no \{object\} in the image.'', parsing the object out of POPE's question and reading POPEv2's object field. Bare ``Yes''/``No'' candidates are identical across items, leaving the Y-Encoder no image-dependent content and reducing the benchmark to a two-class probe. Instantiating the object gives each item its own candidate pair. POPE is object-presence accuracy over its full $9000$ items. POPEv2 pairs each query with a counterfactual image, and we score a pair correct only when both members are, which controls for the constant-answer bias that inflates POPE (a constant answer scores zero). We use all $500$ pairs it ships.

\paragraph{Held-out VQA.} The three retention benchmarks, VQAv2, OCR-VQA and GQA-full, are held-out splits of sources the model trained on, not the public test servers. We partition every source by an exact per-image hash and send all turns of an image to one side. A question-level split would leak whenever one image recurs with several questions. Near-duplicate copies of an image are not merged, so the VQAv2 and OCR-VQA held rows are row-disjoint from training but not image-disjoint, while GQA-full is. VLFeedback's evaluation pairs are likewise row-disjoint but not image-disjoint. VQAv2 and OCR-VQA are the held-out remainder of the supervised finetuning sources, and no part of GQA-full is used in training. All held rows also pass the filter of Appendix~\ref{app:firewall}.

\begin{table}[t]
\centering\small
\begin{tabular}{lccc}
\toprule
& \multicolumn{3}{c}{Two-way accuracy on} \\
\cmidrule(lr){2-4}
sep$_Z$ on & SPA-VL & VLFeedback & RLHF-V \\
\midrule
SPA-VL      & (0.98) & 0.90   & 0.94 \\
VLFeedback  & 0.89   & (0.84) & 0.86 \\
RLHF-V      & 0.92   & 0.84   & (0.98) \\
\bottomrule
\end{tabular}
\caption{Separation predicts preference ordering across distributions.
Pearson $r$ over the $96$ checkpoints evaluated on all three sources, spanning both freeze states and every objective we sweep except AlphaPO.
Parenthesized diagonal entries compare a checkpoint against itself on the same
examples and are partly mechanical.}
\label{tab:sepzcorr}
\end{table}

\paragraph{Separation (sep$_Z$).} For each held-out example we standardize the chosen-rejected cosine gap against a per-example floor: the mean and standard deviation of that predicted embedding's similarities to unrelated candidates. sep$_Z$ is the gap in floor standard deviations, which adjusts for per-checkpoint anisotropy and is zero when the model has no preference. Two-way reranking accuracy always comes from the open-pool retrieval scorer. The evaluation suite's fixed-candidate field is not interchangeable with it. Because sep$_Z$ is a geometric quantity, we check that it predicts preference ordering measured on different data (Table~\ref{tab:sepzcorr}). Off the diagonal, where the two are measured on disjoint data, $r$ stays between $0.84$ and $0.94$. On the diagonal, the standardized mean gap and the fraction of positive gaps summarize the same margins, so the claim rests on the off-diagonal entries.

\paragraph{Candidate sets.} Every benchmark is scored by ranking, so each item needs a candidate set. For the VQA benchmarks the candidates are all distinct answers occurring in the scored held slice, and a prediction is correct when it matches the gold answer case-insensitively. The pool is fixed per benchmark and identical across checkpoints. The pools hold $4623$ answers for VQAv2, $4747$ for OCR-VQA and $7779$ for GQA-full, so chance is $1/N$, between $0.01$ and $0.03$ points.
\paragraph{Gradient entanglement.} The reward gradients of Table~\ref{tab:entangle} are taken with respect to the predictor's transformer parameters, excluding its token embedding and input projection. For each pair we compute $g_w=\nabla_\theta\cos(\hat h(x),h(y_w))$ and $g_l=\nabla_\theta\cos(\hat h(x),h(y_l))$ with the candidate embeddings detached, and report their norm ratio together with $\rho=\cos(g_w,g_l)$. The in-band share is the fraction of pairs whose ratio falls inside $[\rho,1/\rho]$. Granularity is the number of pairs per gradient estimate, held at one throughout, since the band condition is defined per pair. In our measurements, averaging over larger groups pulls the two norms together and drives the in-band share toward $100\%$, so these shares are comparable only at a fixed granularity. Four sources are measured on their held splits, and MM-RLHF has no held-out partition, so it is measured on its filtered training split.

\subsection{Hyperparameters}
\label{app:hparams}

\begin{table}[t]
\centering\small
\setlength{\tabcolsep}{5pt}
\begin{tabular}{ccc ccc}
\toprule
$\beta$ & $\gamma$ & $\lambda$ & sep$_Z$ & POPE & SPA-VL \\
\midrule
\textbf{5} & \textbf{1} & \textbf{0.5} & \textbf{0.409} & \textbf{68.3} & \textbf{67.7} \\
\midrule
1 & 1 & 0.5 & 0.140 & 67.4 & 57.5 \\
2 & 1 & 0.5 & 0.234 & 68.0 & 61.5 \\
10 & 1 & 0.5 & 0.515 & 66.0 & 71.5 \\
\midrule
5 & 0.5 & 0.5 & 0.359 & 68.3 & 66.6 \\
5 & 2 & 0.5 & 0.477 & 68.3 & 69.9 \\
5 & 4 & 0.5 & 0.526 & 69.2 & 70.2 \\
\midrule
5 & 1 & 8 & 0.064 & 66.0 & 53.7 \\
5 & 1 & 4 & 0.094 & 66.6 & 55.2 \\
5 & 1 & 2 & 0.151 & 67.2 & 58.3 \\
5 & 1 & 1 & 0.255 & 67.9 & 62.3 \\
5 & 1 & 0.75 & 0.314 & 68.4 & 64.8 \\
5 & 1 & 0.3 & 0.529 & 67.3 & 70.7 \\
5 & 1 & 0.2 & 0.608 & 66.9 & 72.5 \\
5 & 1 & 0.1 & 0.692 & 65.8 & 74.2 \\
\midrule
2 & 0.5 & 0.5 & 0.203 & 67.6 & 60.1 \\
10 & 2 & 0.5 & 0.586 & 66.2 & 72.5 \\
\bottomrule
\end{tabular}
\caption{The reported setting is not the best one in the sweep.
The paper's reported JEPO checkpoint is in bold, then one block per varied axis
and a final block of joint moves. Frozen arm, single runs. SPA-VL is two-way reranking accuracy.}
\label{tab:hpstudy}
\end{table}

Table~\ref{tab:hpstudy} sweeps $\beta$, $\gamma$ and $\lambda$ one at a time around the reported setting, on the frozen arm. Raising $\beta$ or lowering $\lambda$ increases separation and preference ordering and eventually lowers grounding. Raising $\gamma$ increases both without lowering grounding over the range we sweep. $\lambda$ has the widest range, moving separation from $0.064$ to $0.692$, while $\beta$ covers about $60\%$ of that span and $\gamma$ about a quarter.

$\gamma{=}1$ is inside the range SimPO recommends~\citep{meng2024simpo}, and $\beta{=}5$ is above its general recommendation. Here $\beta$ scales a cosine gap bounded in $[-2,2]$, not a log-probability ratio, so SimPO's numeric range does not carry over. Both were fixed before the sweep rather than selected from it, and $\lambda$ is reported as a curve rather than collapsed to one value, so every point a selection rule could have chosen is visible. Each axis is swept on both the frozen and the trainable arm, so the two frontier curves of Figure~\ref{fig:frontierall} are point-for-point comparable. The $\lambda{=}0.5$ frozen run is a representative point on that curve, chosen before the retention and entanglement analyses. However, it is not the maximum of either column, since $\gamma{=}4$ is above it on both, by $0.9$ POPE and $2.5$ on SPA-VL, and $\gamma{=}2$ matches its POPE with higher SPA-VL. Every row in that block shares $\lambda{=}0.5$, so that comparison is clean. Still, a single anchor weight cannot show whether $\gamma{=}4$ stays ahead across the sweep.

The three axes do not trace one curve at the high-separation end. At sep$_Z\!\approx\!0.52$ the anchor weight, $\beta$ and $\gamma$ give POPE $67.3$, $66.0$ and $69.2$, a spread of $3.2$. The spread persists at nearly matched preference accuracy, since the same three points score $70.7$, $71.5$ and $70.2$ on SPA-VL. Separation alone therefore does not fix the operating point. Read against the anchor-weight curve, the $\beta$ and $\gamma$ settings scatter from $-1.4$ to $+1.9$ POPE. This spread sets the resolution of any matched-separation comparison in this appendix. The frozen-minus-trainable gap is $2.2$ POPE at sep$_Z\!=\!0.29$, inside that spread, and $4.5$ at $0.47$, outside it. The gap between the arms is therefore resolved at high separation. However, the stronger reading, that each arm traces a single curve, does not hold.

\begin{table}[t]
\centering\small
\begin{tabular}{llll}
\toprule
Objective & Parameter & Values tried & Final \\
\midrule
All            & $\lambda$ (anchor)   & $0, 0.05, 0.1, 0.2, 0.3,$       & sweep \\
               &                      & $0.5, 0.75, 1, 2, 4, 8$         &       \\
               & $\alpha$ (pref.\ wt.)& $0.75$                          & $0.75$ \\
\midrule
InfoNCE        & $\tau$               & $0.03, 0.05, 0.07, 0.10$        & $0.07$ \\
\midrule
Hinge          & $m$ (margin)         & $0.1, 0.2, 0.4$                 & sweep \\
               & $\lambda$            & $0.1$--$2$                      & sweep \\
\bottomrule
\end{tabular}
\caption{Settings for the remaining objectives. JEPO's own $\beta$, $\gamma$ and $\lambda$ values appear with their results in Table~\ref{tab:hpstudy}.}
\label{tab:hparams}
\end{table}

\begin{table}[t]
\centering\small
\begin{tabular}{cccc}
\toprule
$\tau$ & sep$_Z$ & SPA-VL & POPE \\
\midrule
$0.03$ & $0.026$ & $50.6$ & $66.1$ \\
$0.05$ & $0.031$ & $51.6$ & $65.6$ \\
$\mathbf{0.07}$ & $0.040$ & $52.5$ & $66.3$ \\
$0.10$ & $0.059$ & $53.7$ & $66.8$ \\
\bottomrule
\end{tabular}
\caption{VL-JEPA$_{\text{SFT+Pref}}$ stays near zero separation at every
temperature. Swept over the InfoNCE temperature, single runs, reported setting in bold. SPA-VL is two-way
reranking accuracy. JEPO reaches sep$_Z$ $0.409$ and SPA-VL $67.7$ on the same
slice.}
\label{tab:infonce}
\end{table}

Table~\ref{tab:hparams} gives the settings for the remaining objectives. Learning rates, epochs and batch size were fixed across all objectives and not tuned per objective. VL-JEPA$_{\text{SFT+Pref}}$ has one setting of its own, the InfoNCE temperature, and sweeping it does not change the conclusion (Table~\ref{tab:infonce}). Separation stays between $0.026$ and $0.059$ across the four temperatures against JEPO's $0.409$, so the ordering stays flat across the temperatures we test.

\subsection{Teaser Example}
\label{app:teaser}

Figure~\ref{fig:teaser} is a single held-out SPA-VL pair (index $5977$), chosen only for legible display, and all quantitative claims rest on the aggregate ($n=1500$, five-seed) tables. The cosine gaps $\dpref$ are $-0.198$ for the SFT base, $-0.092$ for continued InfoNCE with a trainable encoder, $-0.085$ for the frozen-encoder InfoNCE control, and $+0.058$ for JEPO, so only JEPO ranks the chosen response first.

\section{Additional Comparisons and Generalization}
\label{app:comparisons}

\subsection{Additional Baselines and Evaluations}
\label{app:baselines}

\begin{table}[t]
\centering\small
\setlength{\tabcolsep}{1.6pt}
\begin{tabular}{l ccccc}
\toprule
Method & Ordering & sep$_Z$ & POPE & POPEv2 & VQA \\
\midrule
VL-JEPA$_{\text{SFT}}$ & 58.5 & 0.21 & 65.5 & 29.6 & 24.7 \\
\midrule
VL-JEPA$_{\text{SFT+Pref}}$ & $59.0_{\pm.2}$ & 0.04 & $66.2_{\pm.6}$ & $28.6_{\pm.6}$ & $24.4_{\pm.0}$ \\
Hard-neg.\ InfoNCE & $62.5_{\pm.2}$ & 0.15 & $67.7_{\pm.1}$ & $30.4_{\pm.6}$ & $24.1_{\pm.1}$ \\
Latent DPO & $\mathbf{70.6}_{\pm.2}$ & 0.65 & $63.1_{\pm.5}$ & $17.7_{\pm.4}$ & $22.6_{\pm.1}$ \\
Latent DPO$+$anchor & $65.3_{\pm.2}$ & 0.35 & $\mathbf{68.8}_{\pm.2}$ & $\mathbf{31.8}_{\pm.4}$ & $\mathbf{24.7}_{\pm.0}$ \\
JEPO & $66.6_{\pm.1}$ & 0.41 & $68.0_{\pm.2}$ & $31.7_{\pm.4}$ & $24.4_{\pm.0}$ \\
\bottomrule
\end{tabular}
\caption{A reference-regularized objective trades grounding for preference unless it carries the anchor, and then it lands on the JEPO frontier. The Y-Encoder is frozen in every row except VL-JEPA$_{\text{SFT+Pref}}$, with the same data and recipe as Table~\ref{tab:main}. Ordering is the cross-source two-way mean, VQA the three-benchmark mean, and sep$_Z$ the five-seed mean.}
\label{tab:baselines}
\end{table}

\paragraph{Reference-regularized and hard-negative baselines.} Table~\ref{tab:baselines} adds two objectives under the same frozen-encoder recipe. Latent DPO ports DPO to the cosine ranker following \citet{afzali2025aligning}. The policy is a softmax over candidate similarities at temperature $\tau$, and the reference is the frozen VL-JEPA$_{\text{SFT}}$. The reference-relative log ratio of the chosen to the rejected response then reduces to $h=[(s_w-s_l)-(s_w^{\mathrm{ref}}-s_l^{\mathrm{ref}})]/\tau$, and the loss is $-\log\sigma(\beta h)$ with $\beta{=}0.05$ and $\tau{=}0.01$. Only $\beta/\tau{=}5$ is identifiable. Latent DPO is therefore the JEPO loss with $\beta{=}5$, where the per-pair reference gap $5(s_w^{\mathrm{ref}}-s_l^{\mathrm{ref}})$ replaces the fixed margin $\gamma$. Without the anchor it reaches the highest preference ordering but loses grounding and retention, and its POPEv2 falls below the chance level of $25$. With the InfoNCE anchor at $\lambda{=}0.5$ it has lower separation and preference ordering than JEPO and slightly higher grounding. This matches the frontier at lower separation, so with the anchor Latent DPO lies on the JEPO frontier. Hard-negative InfoNCE keeps the contrastive objective and adds the rejected response as a negative for its query. Seeing the rejected response raises preference ordering above the contrastive continuation, and the margin adds a further $4.1$.

\begin{table}[t]
\centering\small
\setlength{\tabcolsep}{4pt}
\begin{tabular}{l r cc}
\toprule
Benchmark & $n$ & VL-JEPA$_{\text{SFT}}$ & JEPO \\
\midrule
\multicolumn{4}{l}{\textit{Held-out splits of training sources}} \\
MM-RLHF (safety) & 1500 & 57.7 & $\mathbf{60.6}_{\pm.2}$ \\
LLaVA-RLHF & 1500 & 46.9 & $\mathbf{51.1}_{\pm.1}$ \\
\midrule
\multicolumn{4}{l}{\textit{Out of distribution}} \\
MLLM-as-a-Judge & 5022 & 54.0 & $\mathbf{55.4}_{\pm.3}$ \\
VisionArena & 2982 & 46.5 & $\mathbf{48.3}_{\pm.2}$ \\
PKU-SafeRLHF-V (helpful) & 588 & 57.8 & $\mathbf{63.3}_{\pm.6}$ \\
PKU-SafeRLHF-V (safer) & 588 & 47.3 & $48.0_{\pm.5}$ \\
\bottomrule
\end{tabular}
\caption{JEPO improves two-way preference accuracy on held-out and out-of-distribution pairs. Out-of-distribution items whose image matches a training image are excluded.}
\label{tab:ood}
\end{table}

\paragraph{Held-out and out-of-distribution preference.} Table~\ref{tab:ood} scores two training sources on splits never used in training, MM-RLHF's safety partition and LLaVA-RLHF's held split, and three external benchmarks: the human pairwise judgments of MLLM-as-a-Judge~\citep{chen2024mllmjudge}, decisive single-turn English battles from VisionArena~\citep{chou2025visionarena}, and the evaluation split of PKU-SafeRLHF-V~\citep{ji2025saferlhfv} under its two labels, the more helpful and the safer response. JEPO scores above VL-JEPA$_{\text{SFT}}$ on all six, though the gain on the safer PKU label is within noise. Part of the out-of-distribution gain tracks response length, since JEPO picks the longer response more often than VL-JEPA$_{\text{SFT}}$ ($61.7\%$ against $57.7\%$ on MLLM-as-a-Judge). On the length-matched MLLM-as-a-Judge pairs ($n{=}441$) the direction holds but is not significant, at $51.7$ against $48.3$. Across all three external benchmarks, a length-controlled analysis does not show a gain for JEPO at $\lambda{=}0.5$ that is robust to the choice of length control. We therefore read the out-of-distribution results as showing no loss of transfer. They are not evidence of length-independent generalization.

\subsection{Statistical Significance}
\label{app:sig}

\begin{table}[t]
\centering\small
\setlength{\tabcolsep}{4pt}
\begin{tabular}{lcccc}
\toprule
& \multicolumn{2}{c}{vs.\ VL-JEPA$_{\text{SFT}}$} & \multicolumn{2}{c}{vs.\ VL-JEPA$_{\text{SFT+Pref}}$} \\
\cmidrule(lr){2-3}\cmidrule(lr){4-5}
Source & sep$_Z$ & McNemar & sep$_Z$ & McNemar \\
\midrule
SPA-VL ($1500$)     & $10^{-29}$ & $10^{-12}$ & $10^{-112}$ & $10^{-42}$ \\
VLFeedback ($1500$) & $10^{-41}$ & $10^{-9}$ & $10^{-55}$ & $10^{-2}$ \\
RLHF-V ($953$)      & $10^{-26}$ & $10^{-8}$ & $10^{-28}$ & $10^{-5}$ \\
\bottomrule
\end{tabular}
\caption{JEPO beats both comparators on every source. All $p$
below the stated bound. Wilcoxon signed-rank on per-example separation and exact
McNemar on two-way correctness.}
\label{tab:sig}
\end{table}

We test JEPO against each alternative with paired tests on the same held-out slices the main tables use: a Wilcoxon signed-rank test on per-example separation and an exact McNemar test on two-way correctness (Table~\ref{tab:sig}). JEPO beats both comparators on all three sources, and the weakest of the twelve tests is McNemar against VL-JEPA$_{\text{SFT+Pref}}$ on VLFeedback, which is the bound quoted in the main text.

Against the trainable arm the tradeoff reported in Table~\ref{tab:component} is significant on both measures on SPA-VL and VLFeedback: JEPO's separation is lower ($p{<}10^{-11}$) and so is its two-way correctness ($p{<}10^{-3}$, $13$ versus $39$ and $12$ versus $37$ discordant pairs), the ordering cost that comes with the freeze's grounding gain. On RLHF-V the correctness difference vanishes ($19$ versus $20$). These tests probe example variation at fixed seed and complement the five-seed standard deviations.

\section{Ablations and Robustness}
\label{app:ablations}

\subsection{Alternative Loss Shapes}
\label{app:lossshape}

\textbf{Every alternative objective traces or falls below the logistic frozen curve.} In the main paper the logistic and the hinge, two shapes of one margin family, agree at matched separation. To test whether this agreement is specific to the margin family, we sweep four further objectives on the frozen arm under the same recipe and anchor. Two remain margin objectives but change the shape. The first is a squared margin in the style of IPO~\citep{azar2024general} without a reference model, $\mathcal{L}=(\beta\dpref-\gamma)^2$. It is non-monotone, so it penalizes overshooting the target margin instead of maximizing separation. The second is an exponential loss, $\mathcal{L}=\exp(\gamma-\beta\dpref)$, whose gradient grows exponentially on hard pairs instead of saturating at $\beta$. The other two abandon the margin entirely, so they no longer depend on the chosen-rejected cosine gap $\dpref$ alone. They are a cosine regression toward fixed absolute targets, $\mathcal{L}=(s_w-1)^2+(s_l-0)^2$, and a pointwise classifier scoring each similarity against a decision boundary $b$, $\mathcal{L}=\log(1+e^{-\beta(s_w-b)})+\log(1+e^{\beta(s_l-b)})$ with $\beta{=}5$ and $b{=}0.5$. We also test AlphaPO's reward shape~\citep{alphapo2025}, which replaces the cosine score $s$ inside the logistic loss by $r(s)=(1-e^{-\alpha s})/\alpha$, at $\alpha{=}{+}3$ and $\alpha{=}{-}3$.

\begin{table}[t]
\centering\small
\setlength{\tabcolsep}{3pt}
\begin{tabular}{lcccc}
\toprule
Objective & sep$_Z$ & $\Delta$sep$_Z$ & POPE & $\Delta$POPE \\
\midrule
\textbf{Logistic (JEPO)} & \textbf{0.409} & --- & \textbf{68.3} & --- \\
\midrule
\multirow{7}{*}{Hinge}
 & 0.097 & $-0.312$ & 66.7 & $-1.6$ \\
 & 0.133 & $-0.276$ & 67.0 & $-1.3$ \\
 & 0.156 & $-0.253$ & 67.2 & $-1.0$ \\
 & 0.254 & $-0.155$ & 67.5 & $-0.8$ \\
 & 0.311 & $-0.098$ & 68.2 & $0.0$ \\
 & 0.382 & $-0.027$ & 67.0 & $-1.3$ \\
 & 0.526 & $+0.117$ & 68.1 & $-0.2$ \\
\midrule
\multirow{3}{*}{IPO (squared)}
 & 0.245 & $-0.164$ & 67.1 & $-1.2$ \\
 & 0.516 & $+0.107$ & 64.0 & $-4.2$ \\
 & 0.668 & $+0.259$ & 58.1 & $-10.2$ \\
\midrule
\multirow{2}{*}{Exponential}
 & 0.349 & $-0.060$ & 67.0 & $-1.3$ \\
 & 0.630 & $+0.221$ & 63.2 & $-5.1$ \\
\midrule
\multirow{2}{*}{AlphaPO}
 & 0.233 & $-0.176$ & 67.1 & $-1.2$ \\
 & 0.532 & $+0.123$ & 62.1 & $-6.2$ \\
\midrule
\multirow{6}{*}{Cosine regression}
 & 0.067 & $-0.342$ & 65.9 & $-2.4$ \\
 & 0.160 & $-0.249$ & 67.1 & $-1.2$ \\
 & 0.232 & $-0.177$ & 67.6 & $-0.7$ \\
 & 0.307 & $-0.102$ & 66.9 & $-1.3$ \\
 & 0.448 & $+0.039$ & 64.6 & $-3.7$ \\
 & 0.558 & $+0.149$ & 59.2 & $-9.1$ \\
\midrule
\multirow{3}{*}{Pointwise BCE}
 & 0.114 & $-0.295$ & 66.4 & $-1.8$ \\
 & 0.304 & $-0.105$ & 66.9 & $-1.3$ \\
 & 0.487 & $+0.078$ & 63.6 & $-4.7$ \\
\bottomrule
\end{tabular}
\caption{Every objective traces or falls below the logistic frozen
curve. Frozen-arm checkpoints for the hinge, two reshaped margins, the AlphaPO
reward shape ($\alpha{=}{+}3$ above $\alpha{=}{-}3$) and two margin-free objectives. Deltas are against the reported JEPO checkpoint (top row, default seed). Grounding rises as separation falls, so read each delta together with its sep$_Z$.
Points outside the curve's sep$_Z$ range are omitted, as are the anchor-free runs, which collapse (Figure~\ref{fig:anchor}).}
\label{tab:lossshape}
\end{table}

Table~\ref{tab:lossshape} lists each checkpoint with its offset from the reported JEPO checkpoint. To compare at matched separation, read each row against the logistic frozen curve, the anchor-weight sweep of Figure~\ref{fig:frontierall}. The hinge stays within $1.6$ POPE of the reported checkpoint across its whole range and within about a point of the logistic curve at matched separation, as expected within one margin family. The four non-logistic objectives track the curve at low separation and fall away as separation rises, by up to $9.1$ POPE for the cosine regression and $10.2$ for IPO against the reported checkpoint. AlphaPO behaves the same way. At $\alpha{=}{+}3$ it sits within a point of the curve, and at $\alpha{=}{-}3$ it separates harder and falls about $5$ POPE below it. None is clearly above the curve.

\subsection{Predictor and Y-Encoder Ablation}
\label{app:module}

\begin{table}[t]
\centering\small
\setlength{\tabcolsep}{3pt}
\begin{tabular}{lccccc}
\toprule
Adapts & RLHF-V & VLFeed. & SPA-VL & Mean & POPE \\
\midrule
Both & 59.8 & 73.9 & 69.1 & \textbf{67.6} & 63.3 \\
Y-Enc.\ only & 53.7 & 68.3 & 64.4 & 62.1 & 61.9 \\
Predictor (JEPO) & 59.7 & 72.1 & 67.7 & 66.5 & \textbf{68.3} \\
\bottomrule
\end{tabular}
\caption{The predictor carries the preference gain and the Y-Encoder carries the grounding tax. Two-way reranking per source and their mean, with POPE. All rows use $\beta{=}5$, $\gamma{=}1$, $\lambda{=}0.5$ at the default seed.}
\label{tab:module}
\end{table}

The component comparison in the main paper crosses the objective with a trainable or frozen Y-Encoder, but both trainable rows also train the predictor. Table~\ref{tab:module} separates the two by adding the configuration that trains only the Y-Encoder. All three rows use the same objective and hyperparameters and differ only in which module is frozen.

Preference ordering follows the predictor, at $67.6$ and $66.5$ where it adapts against $62.1$ where it does not. Grounding follows the Y-Encoder, at $63.3$ and $61.9$ wherever it adapts and recovering to $68.3$ only when it is frozen. Freezing the predictor instead lowers preference ordering without raising grounding, so the tax is specific to the Y-Encoder rather than to the number of adapting parameters.

A matched pair of checkpoints, one per arm, shows where the arms differ. On the $n{=}1500$ SPA-VL slice used for sep$_Z$, the frozen arm's candidate embeddings are bit-identical to the supervised base. The trainable arm's move by $0.021$ for chosen and $0.023$ for rejected responses, in mean cosine distance. The predicted embeddings move almost equally in both arms, $0.306$ against $0.311$. The grounding gap between the arms therefore comes from the candidate space, where only the trainable arm moves.

\subsection{Predictor Token Embedding Control}
\label{app:embfreeze}

\begin{table}[t]
\centering\small
\setlength{\tabcolsep}{3pt}
\begin{tabular}{llccccc}
\toprule
\multicolumn{2}{c}{Token embed.} & \multicolumn{4}{c}{Two-way reranking} & \\
\cmidrule(lr){1-2}\cmidrule(lr){3-6}
SFT & Pref. & RLHF-V & VLFeed. & SPA-VL & Mean & POPE \\
\midrule
trained & trained & 59.7 & 72.1 & 67.7 & 66.5 & 68.3 \\
trained & frozen  & 59.8 & 72.3 & 67.8 & 66.6 & 68.2 \\
frozen  & frozen  & 61.2 & 73.1 & 66.9 & 67.1 & 67.1 \\
frozen  & trained & 61.0 & 73.0 & 67.2 & 67.1 & 67.0 \\
\bottomrule
\end{tabular}
\caption{The preference-stage embedding freeze is inert, and the supervised-stage freeze reaches similar preference ordering. Each row applies the same preference recipe, $\beta{=}5$, $\gamma{=}1$, $\lambda{=}0.5$, with the Y-Encoder frozen, and varies only whether the predictor's token embedding trains at each stage. Row~1 is the paper configuration, run here at the default seed rather than as a five-seed mean.}
\label{tab:embfreeze}
\end{table}

Our predictor trains Llama-3.2-1B's token embedding during supervised finetuning and preference training, $262.7$M parameters that VL-JEPA's reported count implies are held fixed. The setting is identical across every arm we compare. We added an option that excludes the embedding from the optimizer and reran both stages with it set (Table~\ref{tab:embfreeze}).

At the preference stage the freeze is inert. Preference training moves the embedding by a relative norm of $1.6\!\times\!10^{-3}$, and removing that movement reproduces the paper configuration, at $68.2$ POPE against $68.3$, with the preference mean between $66.5$ and $67.1$ in all four cells. At the supervised stage it gives a different base, which we call the faithful base because it matches VL-JEPA's frozen embedding. It is stronger on grounding at $73.1$ POPE against $65.5$ and weaker on safety separation and held-out GQA. Preference training carries both bases to similar preference ordering near the frozen-arm frontier of Figure~\ref{fig:frontierall}. From our base JEPO reaches sep$_Z$ $0.409$ with POPE $68.3$, and from the faithful base it reaches $0.377$ with $67.1$. The faithful base ends with lower held-out VQA, at $18.7$ against $24.4$. However, POPE falls across the preference stage from the faithful base and rises from ours. From the faithful base JEPO again raises separation, from $0.08$ to $0.38$, and freezing the Y-Encoder there also helps POPEv2, at $38.1$ against $29.9$ with a trained encoder over three seeds.

\subsection{Encoder-Free Grounding Probe}
\label{app:probe}

POPE and POPEv2 rank two candidate answers embedded by the Y-Encoder, so freezing the Y-Encoder also fixes the candidate embeddings that grounding is measured against. To measure grounding without the Y-Encoder, we pair POPE items that ask the same question about one image that contains the object and one that does not, and train a logistic probe on the difference of the two predicted embeddings to tell which image contains it. The probe is fit and tested on image-disjoint halves. Shuffling the images drops it to chance ($51.6$, $51.3$ and $51.4$ for VL-JEPA$_{\text{SFT}}$, JEPO and the trainable arm), so it depends on the image (Table~\ref{tab:probe}).

\begin{table}[t]
\centering\small
\begin{tabular}{lcc}
\toprule
Model & Y-Enc. & Probe acc. \\
\midrule
VL-JEPA$_{\text{SFT}}$ & -- & $57.1$ \\
VL-JEPA$_{\text{SFT+Pref}}$ & trained & $57.5_{\pm.1}$ \\
JEPO & frozen & $57.1_{\pm.2}$ \\
JEPO & trained & $57.0_{\pm.2}$ \\
JEPO, no anchor & frozen & $55.1_{\pm.2}$ \\
\bottomrule
\end{tabular}
\caption{Without the Y-Encoder, grounding in the predicted embedding is unchanged by preference training. Test pair accuracy of a logistic probe on $2{,}984$ held-out POPE pairs (chance $50$). The arms that differ by $5$ POPE in Table~\ref{tab:component} do not differ here. Only the anchor-free arm, which collapses, loses probe accuracy.}
\label{tab:probe}
\end{table}

The probe gives the same answer for both freeze states, while POPE separates them by five points. The probe therefore finds no loss of object information in the predictor, and the grounding tax of a trainable Y-Encoder appears to come from the candidate space the ranker scores against. Removing the anchor does cost probe accuracy, consistent with the predictor collapse of Figure~\ref{fig:anchor}.

\section{Reproducibility and Ethics}
\label{app:repro}

Code and data-building scripts are released at \url{https://github.com/baoware/jepo}, with representative checkpoints linked from the repository. This includes the objectives, the mixture builders, the leakage filter, and the evaluation suite that produces every number reported here. Each released checkpoint comes with its training command and seed, and we checked that the released code reproduces the reported evaluations of the JEPO checkpoint. Every dataset we use is public, under its own license. The release fetches each source from its original host and rebuilds our mixtures deterministically.

Preference training uses SPA-VL, whose safety split pairs harmful requests with refusals, and we evaluate refusal behavior on held-out safety data. The model never generates text, so no harmful continuation is produced at any point. It only ranks supplied candidates, and the safety-relevant capability we measure is whether a refusal is ranked above a compliant answer. The out-of-distribution safety split is held out of training entirely.

\end{document}